%% file: main.tex
\documentclass[letterpaper, 10 pt, conference]{IEEEtran}
\IEEEoverridecommandlockouts %

\usepackage{amssymb}
\usepackage{comment}
\usepackage{myconfig}
\ifdefined\highlightrevisions\else\renewcommand{\revd}[1]{#1}\fi

\def\BibTeX{{\rm B\kern-.05em{\sc i\kern-.025em b}\kern-.08em
    T\kern-.1667em\lower.7ex\hbox{E}\kern-.125emX}}
\begin{document}
\bstctlcite{BSTcontrol} %

\title{Contact Force on Demand: A Factored Diffusion Policy with Closed-Loop Compliant Execution
}

\author{Malek Aburub$^{1,2}$, Cristian C. Beltran-Hernandez$^{1*}$, Masashi Hamaya$^{1}$, and Kensuke Harada$^{2,3}$%
\thanks{$^{1}$ OMRON SINIC X Corporation, Tokyo, Japan.}%
\thanks{$^{2}$ Graduate School of Engineering Science, The University of Osaka, Japan.}%
\thanks{$^{3}$ National Institute of Advanced Industrial Science and Technology, Japan.}%
\thanks{$^{*}$ Corresponding author: cristian.beltran [at] sinicx.com}%
}

\maketitle

\input{sections/0_abstract}

\begin{IEEEkeywords}
Compliance and impedance control, learning from demonstration, imitation learning, force and tactile sensing, contact-rich manipulation.
\end{IEEEkeywords}

\input{sections/1_introduction}
\input{sections/2_related_work}
\input{sections/3_methodology}
\input{sections/4_experiments}

\input{sections/5_discussion}
\input{sections/6_conclusions}

\bibliographystyle{IEEEtran}
\bibliography{main}

\end{document}

%% file: sections/0_abstract.tex
\begin{abstract}
Contact-rich manipulation tasks, such as wiping and polishing, require the robot to apply a contact force that depends on the material and on the surface. Therefore, demonstrations of a single task often contain several distinct force strategies. \revd{However, a diffusion policy trained on such demonstrations gives no direct control over the force it applies.} In this work, we propose FORce-Targeted Execution (FORTE), a method that sets a force setpoint at \revd{deployment} and regulates the measured force in closed loop. \revd{FORTE uses an action representation we call Factored Contact Targets (FCT), whose force channel is labeled in newtons and kept separate from the motion, so the setpoint can be written into it without changing the motion. Additionally, a setpoint applied without integral feedback leaves a force error that depends on the unknown surface}, so a deterministic execution layer drives the measured force to the setpoint. Experimental validation was performed on a UR3e robot. \revd{The tasks were} wiping an irregular sink surface and \revd{pivoting a box}. \revd{FORTE wipes the same scene at 15 or 35\,N, regardless of the visual cue, and its mean force over the middle of the stroke stays within 0.4\,N of either setpoint.} \revd{Under a heavy payload, a setpoint of 25\,N raises the pivoting success rate from 0/15 to 15/15. The same setpoint sent as a target wrench without the execution layer flips 0/15. On a fragile object, a setpoint of 3\,N flips 15/15 trials and reduces the bend from 40.2 to 17.8 degrees.}
\end{abstract}

%% file: sections/1_introduction.tex
\section{Introduction}
\label{sec:intro}

Many everyday manipulation tasks are contact-rich. Wiping, polishing, and
assembly all require the robot to press a tool against the environment while it
moves along a trajectory. In these tasks, the outcome depends on how hard the
robot presses. A wiping stroke removes a stain only if the sponge presses firmly
enough on the surface, and an insertion can jam or damage the part if the peg is
pushed too hard \cite{b4}. Controlling only the motion of the robot is not
enough. A position-controlled robot follows its trajectory regardless of
what it touches. Thus, \revd{when a stiff robot presses} on a stiff surface, a position
error below one millimeter may already produce contact forces of tens of newtons
\cite{b3}. Outside a structured workcell, the location and the stiffness of the
surface are rarely known that accurately. Therefore, the robot has to measure the
contact force and control it explicitly.

\input{figures_tex/feature_figure.tex}

Compliant control is the standard way to keep such contact safe. Impedance and
admittance controllers \cite{hogan, b2} render the robot as a mass-spring-damper
system, so a position error produces a bounded force instead of a rigid
collision. However, a
compliant controller does not regulate the force. It produces a force equal to
its stiffness times the displacement from a virtual target. The applied force
therefore depends on where the surface actually is. That location is only
known approximately. Active force
control becomes necessary when the force is itself a parameter of the task. 
Consider wiping the irregular surface of a ceramic sink.
The force needed to remove a dried stain is larger than the force needed to wipe
spilled water. The basin is also curved, so the direction in which the sponge
presses changes along the stroke.
The same requirement appears when pivoting a heavy object, which has to be
pressed hard enough to tip it over and not so hard that it deforms or triggers a
protective stop. In both cases, the robot needs a force setpoint that can be
selected at execution time, and a controller that drives the measured force to
that setpoint.

Such a setpoint is easier to demonstrate than to compute, since the force that
removes a dried stain depends on the sponge, on the surface, and on how the tool
is held. It is usually obtained from human demonstrations rather than from a
model of the task \cite{b5}. Diffusion policies suit this kind of data, since
they model multimodal action distributions \cite{diffusionpolicy} and
reproduce more of the demonstrated solutions than a deterministic or a
variational policy \cite{d3il}. However, demonstrations of a contact-rich task
rarely share a single force strategy, and the observations often do not reveal
which strategy is being demonstrated. \revd{A flow-matching policy may then predict a force between the
demonstrated strategies \cite{zhai2025vfp}, and a diffusion policy may sample
one of them stochastically \cite{xue2025reactive}. Previous work addresses this problem during
training, using objectives and architectures that prevent the demonstrated
strategies from being averaged \cite{zhai2025vfp}. However, a policy that
preserves the strategies still decides which force is applied, and the user has
no way to request the force that the task needs. This includes a force beyond
the demonstrated range, such as the press needed for a heavier payload. The Adaptive Compliance
Policy (ACP) \cite{acp} has a related limitation. It predicts a reference
pose, a virtual-target pose, and a stiffness, so the desired force is
implicit in the offset between the two poses. The force can be recovered in newtons from this
offset and the stiffness, but the offset also stores the motion of the robot.
Therefore, changing the force also changes the motion.}

In this work, we propose FORce-Targeted Execution (FORTE), a method that sets a
force setpoint at deployment and regulates the measured force in closed loop  \revd{(\cref{fig:teaser})}.
\revd{FORTE addresses how the force is represented, how it is set at deployment, and
how it is realized by feedback. First, an action representation we call Factored
Contact Targets (FCT) keeps the force magnitude, the contact direction, and the
stiffness as separate channels next to a nominal pose. The force channel is
labeled in newtons, and the nominal pose stores the motion. Therefore, the force
can be changed without changing the motion. Second, the setpoint is written into
the force channel after sampling, or optionally already during sampling by
inpainting \cite{repaint, diffuser}. Third,
an execution layer regulates the measured force along the predicted contact
direction with an integral admittance, since a setpoint applied without integral
feedback leaves an error that depends on the unknown surface. The layer sends
its command to the compliance controller as a target wrench. With the layer,
the override and inpainting give similar results in our experiments.}

This letter presents \revd{three} main contributions:
\begin{itemize}
\item FCT, a factored compliance action in which the contact force is an
explicit channel in newtons\revd{, separate from the motion stored in the nominal
pose}, together with the \revd{post-processing} that extracts its labels
from teleoperated demonstrations without altering the demonstrated motion.

\item \revd{A deployment-time force interface that writes a setpoint in newtons
into the force channel of a trained policy, by a post-hoc override or,
optionally, by inpainting, so that one checkpoint applies forces outside the
demonstrated range without changing its motion.}

\item A closed-loop execution layer that regulates the measured contact force
to the \revd{setpoint along the predicted contact direction}, while keeping the
reference continuous across action chunks.
\end{itemize}

%% file: figures_tex/feature_figure.tex
\begin{figure}[t]
\centerline{\includegraphics[width=0.95\linewidth]{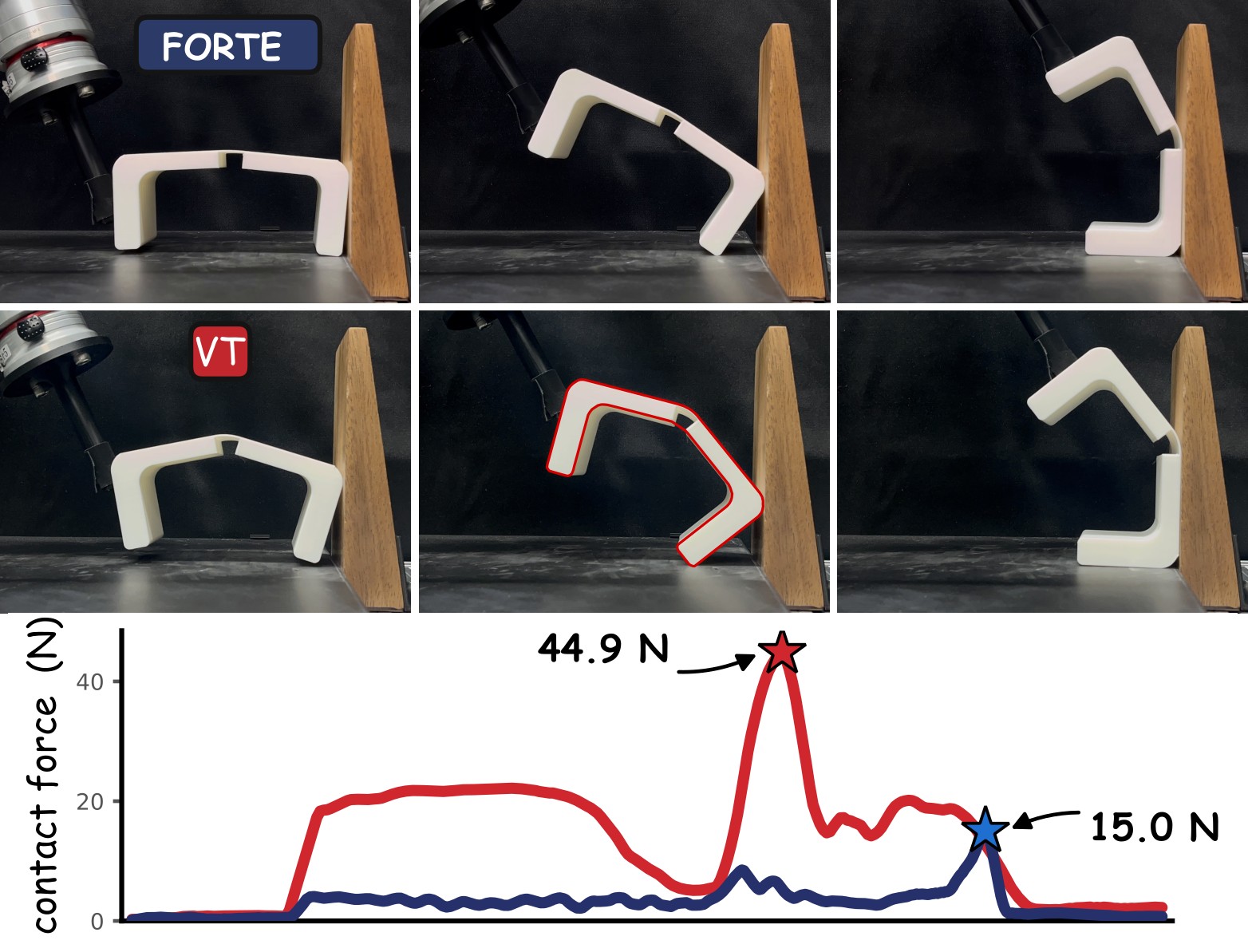}}
\vspace{-2mm}
\caption{\revd{Our proposed method FORTE regulates a desired contact force at
deployment. When pivoting a fragile object, the implicit virtual-target baseline (VT)
peaks at \SI{44.9}{\newton} and deforms the object, while FORTE with a setpoint
of \SI{3}{\newton} peaks at \SI{15.0}{\newton}.}}
\label{fig:teaser}
\vspace{-4mm}
\end{figure}

%% file: sections/2_related_work.tex
\section{Related Work}
\label{sec:related}

Compliant interaction control has a long history, from impedance and admittance
control \cite{hogan} to hybrid force/position control. On position-controlled
manipulators, Forward Dynamics Compliance Control (FDCC) \cite{b2} unifies these
schemes by simulating the forward dynamics of a virtual model, and we use it as
our low-level controller. The stiffness itself can also be a control variable,
learned from demonstration \cite{buchli} or acquired by reinforcement learning
for contact-rich tasks such as peg-in-hole assembly \cite{b3,b4}. Reactive
execution layers based on dynamical systems, such as Dynamical Movement
Primitives (DMPs) \cite{dmp,saveriano,pastor} and passivity-based controllers
\cite{kronander,li2025elastic}, preserve continuity and absorb perturbations at
execution time. However, in all these works the compliance is either scheduled by
the controller or learned offline, and the force cannot be specified at
deployment time. In this work, \revd{we use these components to realize a force
setpoint given to a generative policy} on the robot.

Reactive Diffusion Policy \cite{xue2025reactive}
shows that a diffusion policy can preserve the demonstrated modes, and that
temporal ensembling destroys them. However, the mode that is executed is still
sampled stochastically, and it can drift across action chunks. \revd{The
Variational Flow-matching Policy (VFP) \cite{zhai2025vfp} uses variational
priors and mixture decoders to keep a flow-matching policy from averaging the
demonstrated modes. However, neither work exposes the applied force as a
quantity that a user can set at deployment.}

Force-aware imitation learning can be split into three groups, according to where
the force enters the policy. First, the force is used as an observation, and both
FoAR \cite{he2025foar} and Reactive Diffusion Policy \cite{xue2025reactive} learn
reactive behavior around contact. ImplicitRDP \cite{chen2026implicitrdp} folds
\revd{the slow-fast hierarchy of the latter} into a single denoiser, using causal attention over action-rate
force tokens so that the policy reacts within a chunk. However, the executed action remains a pose, so the
realized force is neither reported nor specified. Second, the compliance is part
of the action and is rendered open loop. Besides ACP \cite{acp}, DexForce
\cite{dexforce} computes force-informed position targets from kinesthetic
demonstrations, while Flow with
the Force Field \cite{flowforce} and MuSe \cite{clark2026multisensory}
reconstruct an ACP-style compliance from a flow-matching policy and from a
predicted future wrench\revd{, respectively}. \revd{However, the force shares the pose offset with the motion, so changing
it after sampling also changes the motion.}
Third, an explicit force reference is tracked downstream, by a switched hybrid
force/position controller \cite{liu2025forcemimic}, by admittance
\cite{xu2026compliant,jang2026wt,li2025hybrid}, or by an integral virtual-target
regulator \cite{ji2026dreaming}. This group is the closest one to our execution
layer. However, \revd{the system produces the force reference, and the user cannot set
it}.

Diffusion models can also be steered at sampling time by guidance, toward returns,
constraints, or a user-intended mode \cite{decisiondiffuser,wang2025inference}.
However, these methods steer spatial or reward quantities. Two previous works
offer force-related \revd{inputs} at deployment time. FORGE \cite{noseworthy2025forge}
conditions a reinforcement learning policy on a maximum-allowable force
threshold, building on desired-force conditioning \cite{b3}. However, the
threshold is a ceiling under which the realized force floats freely. TouchGuide
\cite{zhang2026touchguide} steers a frozen diffusion or flow policy with the
gradient of a learned tactile feasibility score\revd{, which is the mechanism
closest to our optional inpainting}. However, its target is an unlabeled manifold that requires a
task-specific guidance model, and the pose-only action provides no force channel.
In contrast, \revd{our setpoint is a physical force value in newtons, written
into the force channel after sampling and regulated by our execution layer}.

%% file: sections/3_methodology.tex
\section{Method}
\label{sec:method}

\revd{\Cref{fig:overview} gives an overview of FORTE.}

\input{figures_tex/overview_v5}

\subsection{Factored Contact Targets}
\label{sec:fct}

Actions are rendered by a Cartesian compliance controller \cite{b2}. The
controller pulls the end effector toward a virtual target pose
$\bm{x}^v\in SE(3)$ through a Cartesian stiffness matrix
$\bm{K}\in\mathbb{R}^{6\times 6}$. All poses, directions, and the measured
wrench are expressed in \revd{the robot base frame}. An offset
between the virtual target and the \revd{end-effector pose $\bm{x}$} produces
the interaction wrench
\begin{equation}
\begin{bmatrix}\bm{f}\\\bm{\tau}\end{bmatrix}
= \bm{K}\,\bm{e}(\bm{x}^v,\bm{x}),
\label{eq:spring}
\end{equation}
where the twist $\bm{e}$ has translational part \revd{$\bm{p}^v-\bm{p}$} and
rotational part \revd{$\mathrm{Log}(\bm{R}^v\bm{R}^{-1})$}. A larger offset along the
contact direction produces a larger force. A policy can therefore set a contact
force implicitly, by predicting that offset, as in ACP \cite{acp}. However, a
single offset \revd{combines the force magnitude with the contact direction},
and many combinations of offset and
stiffness produce the same force. \revd{Therefore, the force can be read in
newtons from the offset and the stiffness, but it is not a single channel that
can be fixed during sampling. Additionally, to reproduce teleoperated
demonstrations, the offset must also store the commanded motion, so rescaling it
to a new force also changes the motion.}

We therefore reparameterize the same virtual target as FCT. For a single arm,
\begin{equation}
\bm{a} = \big[\;\underbrace{\bm{p}_n,\,\bm{r}_n}_{\text{nominal pose}},\;
\underbrace{\bm{d}_f,\,\bm{d}_\tau}_{\text{directions}},\;
\underbrace{f_n,\,\tau_n}_{\text{\revd{force, torque}}},\;
\underbrace{k}_{\text{stiffness}}\;\big],
\label{eq:action}
\end{equation}
where $\bm{p}_n\in\mathbb{R}^3$ is the nominal position (m) and $\bm{r}_n\in
\mathbb{R}^6$ is \revd{the nominal} orientation in the continuous 6D rotation representation
\cite{ortho6}. The vectors $\bm{d}_f,\bm{d}_\tau\in\mathbb{R}^3$ are the
contact-force direction and the torque axis, \revd{which are unit vectors in contact
and zero vectors otherwise}. The scalars $f_n$ (N) and $\tau_n$ are
the \revd{signed force along $\bm{d}_f$ and the signed torque channel about
$\bm{d}_\tau$}, and $k$ (N/m)
is the translational contact stiffness along $\bm{d}_f$. Two independent directions
preserve the full 6-DOF interaction, so the robot can press along one axis while
twisting about another.

The virtual target is rebuilt as
\begin{align}
\bm{p}^v &= \bm{p}_n + (f_n/k)\,\bm{d}_f,
\label{eq:pv}\\
\bm{R}^v &= \mathrm{Exp}\bigl((\tau_n/k_\tau)\,\bm{d}_\tau\bigr)\,\bm{R}_n,
\label{eq:Rv}
\end{align}
where $\bm{R}_n$ is the rotation matrix of $\bm{r}_n$ and \revd{$k_\tau=kL$
is the rotational stiffness about $\bm{d}_\tau$, with a
characteristic length $L=\SI{1}{\meter}$, so $\tau_n$ is expressed as an equivalent
force (N)}. The matrix $\bm{K}$ is assembled as in
\cite{acp}, with $k$ along $\bm{d}_f$ and $k_\tau$ about $\bm{d}_\tau$. \revd{The
remaining axes have a fixed stiffness of \SI{500}{\newton\per\meter} and \SI{500}{\newton\meter\per\radian}, and
$\bm{K}$ is isotropic at these values out of contact.} The experiments command and
regulate the force channel $f_n$. The torque channels remain in the action so
that the virtual target stays complete.

\subsection{Demonstration Post-Processing}
\label{sec:labels}

Demonstrations are collected by a GELLO-style teleoperation interface \cite{wu2023gello},
through the same compliance controller used at deployment\revd{, with a constant
stiffness $k_0=\SI{500}{\newton\per\meter}$}. Each episode logs the commanded pose
$\bm{x}^{\text{cmd}}$, the measured pose $\bm{x}$, and the wrench. These logs
are converted into the FCT channels of \eqref{eq:action}.

\revd{The stiffness label $k$ follows the force-dependent schedule of ACP \cite{acp}.
It decreases linearly from \SI{1000}{\newton\per\meter} below \SI{1}{\newton} of measured force to
\SI{300}{\newton\per\meter} above \SI{20}{\newton}. Since $k$ differs from $k_0$, the logged command is first converted into
the virtual target that produces the measured force $\bm{F}$ under the label
stiffness, $\bm{p}^v=\bm{p}^{\text{cmd}}+\bm{F}(1/k-1/k_0)$ for
$|\bm{F}|>\SI{1}{\newton}$, and $\bm{p}^v=\bm{p}^{\text{cmd}}$ otherwise, with the
rotation $\bm{R}^v=\bm{R}^{\text{cmd}}$. Post-processing then splits the offset
$\bm{x}^v-\bm{x}$ into a contact term and a motion term.}

In contact, $\bm{d}_f$ is the direction of the measured force. The \revd{signed force}
$f_n$ is recovered from the translational part of \eqref{eq:spring} along that
direction, \revd{$f_n = k\,(\bm{p}^v-\bm{p})\cdot\bm{d}_f$}. The residual displacement
is orthogonal to $\bm{d}_f$ and is assigned to the nominal pose,
\revd{$\bm{p}_n=\bm{p}^v-(f_n/k)\,\bm{d}_f$}. Out of contact, \revd{$\bm{d}_f$ and $f_n$} are
set to zero and the full displacement is assigned to $\bm{p}_n$. \revd{The torque
channels are obtained in the same way about the measured moment axis. With
$\bm{d}_\tau$ the direction of the measured moment, the rotation angle about it
is $\theta=\mathrm{Log}(\bm{R}^v\bm{R}^{-1})\cdot\bm{d}_\tau$, and the labels
are $\tau_n=k_\tau\theta$ and
$\bm{R}_n=\mathrm{Exp}(-\theta\,\bm{d}_\tau)\,\bm{R}^v$. The part of the
rotational offset that is not about $\bm{d}_\tau$ stays in $\bm{R}_n$.}

Rebuilding the virtual target from the FCT action \revd{with \eqref{eq:pv} and
\eqref{eq:Rv}} returns \revd{$(\bm{p}^v,\bm{R}^v)$} exactly. \revd{Therefore, the rebuilt
target reproduces the demonstrated force under the label stiffness. Substituting
$\bm{p}^v$ into $f_n$ relates the label to the measured force,
\begin{equation}
f_n=\bm{F}\!\cdot\!\bm{d}_f
+k\big[(\bm{p}^{\text{cmd}}-\bm{p})\cdot\bm{d}_f-\bm{F}\!\cdot\!\bm{d}_f/k_0\big].
\label{eq:label}
\end{equation}
The label equals the measured force along $\bm{d}_f$ when the demonstration
spring is quasi-static, that is, when $\bm{p}^{\text{cmd}}-\bm{p}=\bm{F}/k_0$.
Otherwise, it differs by $k$ times the deviation of the spring from this static
deflection. The label $f_n$ is therefore distinct from the measured force
$\hat{f}_n$ and from the user setpoint $f^\star$, both introduced below. The
execution layer of \cref{sec:execution} drives the measured force to the
setpoint}.

\subsection{Policy and Training}
\label{sec:policy}

The observation at each control step consists of RGB images from a wrist
camera, the end-effector pose and twist, and a six-axis wrench. The last
\revd{$T_o=2$} steps are encoded into a conditioning vector $\bm{z}$. Images are encoded
by a \revd{ViT-B/32 \cite{dosovitskiy2020image} initialized with the OpenAI CLIP
weights \cite{radford2021clip} and fine-tuned with the policy}. The wrench and
the proprioceptive state are concatenated with those features.

The policy is a diffusion policy \cite{diffusionpolicy} that denoises an FCT
action \eqref{eq:action} of horizon \revd{$H=24$}, conditioned on $\bm{z}$.
\revd{Each sample provides $T_a=20$ steps for execution, and the next sample is
drawn before they run out.}

The denoiser is the Diffusion Transformer (DiT) of
\cite{dasari2025ingredients}, trained under the EDM formulation \cite{edm} with a
preconditioned denoiser and log-normal noise-level sampling. \revd{At deployment,
the probability-flow ODE is integrated with 20 deterministic Euler steps on a
Karras schedule with $\rho=7$, from $\sigma=10$ to $\sigma=0.002$.} An
exponential moving average of the weights is kept for evaluation.

\subsection{\texorpdfstring{\revd{Force Setpoint at Deployment}}{Force Setpoint at Deployment}}
\label{sec:selection}

\revd{At deployment, the execution layer overrides the sampled force channel
$f_n$ with the setpoint $f^\star$ (\cref{sec:execution}). Optionally, $f_n$ can
already be fixed during sampling by diffusion inpainting
\cite{repaint,diffuser}, so that the sampled action carries the setpoint. For
inpainting, $f^\star$ is normalized with the min--max transform of the training
labels, whose range, including transients, covers every tested setpoint.} \revd{After each solver step from $\sigma_i$ to $\sigma_{i+1}$,
the force channel of the noisy sample is replaced by the setpoint diffused to
the new noise level},
\begin{equation}
\revd{[\bm{a}_{\sigma_{i+1}}]_{f,h} \leftarrow f^\star + \sigma_{i+1}\,\epsilon_h,\qquad
\epsilon_h\sim\mathcal{N}(0,1)},
\label{eq:inpaint}
\end{equation}
\revd{with fresh noise at every step, and without resampling or guidance
\cite{repaint,ho2022video}.} \revd{A horizon step $h$ is pinned
only if the clean estimate of the model predicts $f_n>\SI{5}{\newton}$ at that step}
\revd{(\SI{3}{\newton} on the fragile object)}. \revd{Free-space steps, where the label is zero by
construction, are left to the model. On pinned steps,} the sampled force equals
$f^\star$ \revd{after the last solver step}. \revd{The other channels depend on $f^\star$ only
through the response of the denoiser to the pinned values, so their coherence
with the setpoint is not guaranteed \cite{ho2022video}.} 

\subsection{Closed-Loop Execution}
\label{sec:execution}

The sampled FCT action is passed through a deterministic \revd{execution} layer before the
compliance controller. The layer runs at the policy control rate. It keeps the executed
pose reference continuous across action chunks, and it regulates the measured
contact force to the setpoint $f^\star$. Consecutive chunks can disagree at
their boundary, and inference can stall while the next chunk is computed. The
realized force also deviates from $f_n$, since the nominal pose sits at an
unknown offset from the surface and $k$ is only an estimate.

\paragraph{Reference continuity}
Each waypoint \revd{$\bm{p}_n[j]$} is tracked by a second-order filter with damping
ratio $\zeta=1$,
\begin{equation}
\revd{\ddot{\bm{y}} = \omega_p^2(\bm{g}-\bm{y}) + 2\omega_p(\bm{v}_d-\dot{\bm{y}})},
\label{eq:reffilter}
\end{equation}
\revd{where $\omega_p$ was set to \SI{25}{\radian\per\second}.} \revd{Within each control period
$\Delta t$, the target $\bm{g}$ moves from} \revd{$\bm{p}_n[j-1]$} \revd{toward}
\revd{$\bm{p}_n[j]$} \revd{at the velocity feedforward $\bm{v}_d$, which is computed from
consecutive waypoints. The filter is discretized exactly for this linear
target motion, so it is stable for any $\omega_p\Delta t$. Both $\bm{v}_d$ and
$\dot{\bm{y}}$} are magnitude-limited. Orientation
is tracked by the same law in quaternion log-space\revd{, without the
feedforward}. The filter state
\revd{$(\bm{y},\dot{\bm{y}})$} is retained across replanning, so the executed reference is
$C^1$-continuous at chunk boundaries, and the feedforward removes steady-state
lag on constant-velocity segments. Inference runs asynchronously, with a
background thread refilling the queue from which the executed chunk is drawn \cite{shukor2025smolvla}.
The robot does not pause between chunks, since a pause would reset the reference
velocity and appear as a force transient in contact.

\paragraph{Force regulation}
The measured \revd{contact} force is regulated to the setpoint $f^\star$ by an integral
admittance in force units,
\begin{equation}
u \leftarrow u + \Delta t\,k_f\big(f^\star - \hat{f}_n\big),\qquad
f_{\text{cmd}} = \mathrm{sat}\big(f^\star + u\big),
\label{eq:admittance}
\end{equation}
where \revd{$\hat{f}_n = s\,(\bm{F}\!\cdot\!\bm{d}_f)$} is the signed projection of the
measured \revd{force} onto the filtered contact direction and $s$ fixes the sign
convention. \revd{The layer can apply $f_{\text{cmd}}$ in two ways. As a pose
offset, $f_{\text{cmd}}$ replaces $f_n$ in \eqref{eq:pv}, which moves the
virtual target by $f_{\text{cmd}}/k$ along $\bm{d}_f$, and the stiffness of the
controller turns this offset into force. As a target wrench, the virtual target
is the nominal pose, and $f_{\text{cmd}}\bm{d}_f$ is sent to the compliance
controller directly. The integral loop is the same in both cases.} Expressing the integrator in force units
makes $f_{\text{cmd}}$ independent of per-step changes in $k$. The inner
compliance controller already applies the proportional spring term, and the
outer loop removes the quasi-static bias between the setpoint and the measured
force. 
\revd{We assume a quasi-static contact with an environment stiffness $k_e$, and an
inner compliance loop that is much faster than the outer loop. The measured
force then responds to $f_{\text{cmd}}$ with the gain $\gamma=k_e/(k+k_e)$, and
the outer loop is first order with the time constant $1/(\gamma k_f)$. Its
steady state is $\hat{f}_n=f^\star$ for any offset of the nominal pose from the
surface. The time constant equals $1/k_f$ only when the surface is much stiffer
than $k$. The gain was set to $k_f=\SI[per-mode=power]{5}{\per\second}$, which gives a nominal time
constant of \SI{0.2}{\second}.}
\revd{The layer enters contact above \SI{2.0}{\newton} and leaves it below \SI{1.2}{\newton}, and a contact-intent
gate leaves free-space motion open loop. The integrator and the command are
bounded in magnitude and rate.}

\revd{When the policy intends contact, the layer replaces the force channel of
the action with the constant setpoint $f^\star$ and regulates the measured
force to it. This override
after sampling is the setpoint interface of FORTE.}

%% file: figures_tex/overview_v5.tex
\begin{figure*}[t]
\centering
\begin{tikzpicture}[x=1cm, y=1cm, line join=round,
  >={Stealth[length=1.7mm, width=1.25mm]},
  region/.style={fill=ovRegion, draw=black!18, line width=0.5pt, rounded corners=3pt},
  hdr/.style={font=\footnotesize\bfseries, anchor=base west, inner sep=0pt, text=black!85},
  tag/.style={font=\scriptsize, anchor=base west, inner sep=0pt, text=black!55},
  blk/.style={draw=black!70, fill=white, line width=0.6pt, rounded corners=2pt},
  ann/.style={font=\scriptsize, inner sep=1pt, text=black!70},
  mth/.style={font=\footnotesize, inner sep=1pt},
  badge/.style={draw=ovAcc, fill=white, line width=0.5pt, rounded corners=2.5pt,
                font=\scriptsize\bfseries, text=ovAcc, inner sep=1.5pt},
  flow/.style={->, draw=black!80, line width=0.6pt},
  acc/.style={->, draw=ovAcc, line width=0.8pt},
  meas/.style={->, draw=ovMeas, line width=0.7pt},
  cell/.style={draw=black!55, line width=0.5pt, fill=white}]
\definecolor{ovAcc}{RGB}{213,94,0}
\definecolor{ovMeas}{RGB}{0,114,178}
\definecolor{ovRegion}{gray}{0.95}

\useasboundingbox (0,-0.28) rectangle (18.13,4.22);

\def\yb{-0.24}\def\yt{3.48}
\def\xA{8.12}\def\xB{8.27}\def\xBe{14.35}\def\xC{14.50}
\path[region] (0.00,\yb) rectangle (\xA,\yt);
\path[region] (\xB,\yb) rectangle (\xBe,\yt);
\path[region] (\xC,\yb) rectangle (18.13,\yt);
\node[hdr] (hA) at (0.12,\yt-0.28) {FCT policy};
\node[tag] at ([xshift=6pt]hA.base east) {learned, \SI{20}{\hertz}};
\node[hdr] (hB) at (\xB+0.12,\yt-0.28) {Execution layer};
\node[tag] at ([xshift=6pt]hB.base east) {deterministic, \SI{20}{\hertz}};
\node[hdr] (hC) at (\xC+0.12,\yt-0.28) {Compliance control};
\node[tag] at ([xshift=6pt]hC.base east) {\SI{500}{\hertz}};

\def\cx{5.17}\def\cw{2.65}\def\ch{0.55}\def\ctop{2.80}\def\cm{1.18}
\def\yp{2.525}\def\yf{1.425}
\def\xs{7.82}

\draw[blk] (0.12,0.55) rectangle (1.88,2.92);
\begin{scope}
  \clip[rounded corners=1.5pt] (0.32,2.10) rectangle (1.68,2.78);
  \fill[black!14] (0.32,2.10) rectangle (1.68,2.78);
  \fill[black!32] (0.32,2.10) -- (0.32,2.28) .. controls (0.80,2.46) and (1.20,2.47)
    .. (1.68,2.30) -- (1.68,2.10) -- cycle;
  \fill[black!60] (0.93,2.78) -- (0.93,2.52) arc[start angle=180, end angle=360, radius=0.07]
    -- (1.07,2.78) -- cycle;
  \fill[black!45] (0.85,2.78) rectangle (1.15,2.69);
\end{scope}
\draw[black!70, line width=0.6pt, rounded corners=1.5pt] (0.32,2.10) rectangle (1.68,2.78);
\begin{scope}[shift={(0,0.17)}]
  \draw[black!35, line width=0.4pt] (0.32,1.12) -- (0.32,1.75);
  \draw[black!35, line width=0.4pt] (0.32,1.30) -- (1.68,1.30);
  \draw[ovMeas, line width=0.6pt] plot[smooth, tension=0.6] coordinates
    {(0.34,1.31) (0.54,1.33) (0.70,1.55) (0.86,1.66) (1.04,1.60) (1.22,1.67) (1.42,1.62) (1.66,1.64)};
  \draw[ovMeas!45, line width=0.5pt] plot[smooth, tension=0.6] coordinates
    {(0.34,1.29) (0.59,1.27) (0.79,1.20) (0.99,1.24) (1.24,1.18) (1.44,1.22) (1.66,1.20)};
\end{scope}
\node[font=\footnotesize, inner sep=0pt, anchor=base] at (1.00,0.98) {Observation};
\node[font=\scriptsize, inner sep=0pt, anchor=base, text=black!70] at (1.00,0.70) {image, F/T, pose};
\draw[flow] (1.88,1.975) -- node[mth, above=1pt] {$\bm{z}$} (2.25,1.975);

\pgfmathsetseed{11}
\foreach \x/\lvl in {2.25/62, 3.10/34, 3.95/14} {
  \foreach \r in {0,1,3} {
    \foreach \i in {0,1,2} {
      \foreach \j in {0,1} {
        \pgfmathsetmacro\g{4+rnd*\lvl}
        \fill[black!\g] ({\x+\i*0.15},{\ctop-\r*\ch-\j*0.275}) rectangle ++(0.15,-0.275);
      }
    }
  }
  \fill[ovAcc!18] (\x,\ctop-2*\ch) rectangle ++(0.45,-\ch);
  \foreach \r in {0,1,2,3}
    \draw[cell, fill=none] (\x,\ctop-\r*\ch) rectangle ++(0.45,-\ch);
}
\foreach \a/\b in {2.70/3.10, 3.55/3.95, 4.40/4.72}
  \draw[ovAcc, line width=0.7pt, dash pattern=on 1.6pt off 1.1pt] (\a,\yf) -- (\b,\yf);
\draw[black!50, line width=0.5pt, ->] (2.25,0.48) -- (4.40,0.48);
\node[ann, anchor=north, text=black!85] at (3.33,0.44) {diffusion policy};

\draw[cell, draw=black!35] (\cx+0.08,\ctop+0.08) rectangle (\cx+\cw+0.08,\ctop-4*\ch+0.08);
\fill[white] (\cx,\ctop) rectangle (\cx+\cw,\ctop-4*\ch);
\fill[ovAcc!18] (\cx,\ctop-2*\ch) rectangle (\cx+0.60,\ctop-3*\ch);
\foreach \i in {0,1,2,3}
  \draw[cell, fill=none] (\cx,\ctop-\i*\ch) rectangle (\cx+\cw,\ctop-\i*\ch-\ch);
\draw[black!30, line width=0.4pt] (\cx+0.60,\ctop-2*\ch) -- (\cx+0.60,\ctop-3*\ch);
\node[mth, anchor=base] at (\cx+0.58,\ctop-0.34) {$\bm{p}_n,\bm{r}_n$};
\node[mth, anchor=base] at (\cx+0.58,\ctop-\ch-0.34) {$\bm{d}_f,\bm{d}_\tau$};
\node[mth, anchor=base, text=ovAcc] at (\cx+0.30,\ctop-2*\ch-0.34) {$f_n$};
\node[mth, anchor=base] at (\cx+0.86,\ctop-2*\ch-0.34) {$\tau_n$};
\node[mth, anchor=base] at (\cx+0.58,\ctop-3*\ch-0.34) {$k$};
\foreach \i/\g in {0/nominal pose, 1/directions, 2/{force, torque}, 3/stiffness}
  \node[ann, anchor=base west, text=black!60] at (\cx+\cm,\ctop-\i*\ch-0.34) {\g};
\node[ann, text=black!85, anchor=north east] at (\cx+\cw+0.08,\ctop-4*\ch-0.05)
  {Factored Contact Targets (FCT)};

\def\px{9.35}\def\pw{2.62}\def\ph{0.88}
\def\xin{14.70}
\draw[blk] (\px,\yp-0.44) rectangle ++(\pw,\ph);
\begin{scope}[shift={(\px,\yp-0.44)}]
  \node[ann, anchor=base west, text=black!85] at (0.08,0.66) {second-order filter};
  \draw[black!30, line width=0.4pt, dash pattern=on 1pt off 1pt] (1.33,0.06) -- (1.33,0.60);
  \draw[black!80, line width=0.8pt] plot[smooth, tension=0.6] coordinates
    {(0.20,0.10) (0.70,0.15) (1.10,0.20) (1.45,0.31) (1.85,0.43) (2.45,0.53)};
  \foreach \px/\py in {0.20/0.10, 0.45/0.12, 0.70/0.15, 0.95/0.17, 1.20/0.19}
    \fill[black!50] (\px,\py) circle (1.1pt);
  \foreach \px/\py in {1.45/0.44, 1.70/0.46, 1.95/0.49, 2.20/0.51, 2.45/0.54}
    \draw[black!50, line width=0.5pt, fill=white] (\px,\py) circle (1.1pt);
\end{scope}
\draw[flow] (\xs,\yp) -- (\px,\yp);
\draw[flow] (\px+\pw,\yp) -- node[mth, above, pos=0.5] {$\bm{p}_n,\bm{r}_n,\ k$} (\xin,\yp);

\draw[blk] (\px,\yf-0.44) rectangle ++(\pw,\ph);
\begin{scope}[shift={(\px,\yf-0.44)}]
  \draw[ovAcc, line width=0.6pt, dash pattern=on 2pt off 1.2pt] (0.12,0.52) -- (2.52,0.52);
  \node[mth, anchor=south east, text=ovAcc, font=\scriptsize] at (2.55,0.53) {$f^\star$};
  \draw[ovMeas, line width=0.8pt] plot[smooth, tension=0.55] coordinates
    {(0.14,0.08) (0.34,0.40) (0.56,0.64) (0.80,0.56) (1.04,0.47) (1.30,0.53) (1.60,0.52) (2.52,0.52)};
  \node[ann, anchor=base east, text=black!85] at (2.55,0.10) {integral admittance};
\end{scope}
\draw[acc] (\xs,\yf) -- node[mth, above, pos=0.63, text=ovAcc] {$f_n\!\leftarrow\! f^\star$} (\px,\yf);
\draw[acc] (\px+\pw,\yf) -- (\xin,\yf);
\node[badge] at (12.42,\yf) {+TW};
\node[mth, anchor=south, text=ovAcc] at (13.52,\yf+0.02) {$f_{\text{cmd}}\,\bm{d}_f$};
\node[ann, anchor=north] at (13.52,\yf-0.04) {target wrench};

\draw[blk] (\xin,\yf-0.40) rectangle (\xin+0.50,\yp+0.40);
\node[rotate=90, font=\footnotesize, inner sep=0pt] at (\xin+0.25,{0.5*\yf+0.5*\yp}) {FDCC};
\coordinate (fdccE) at (\xin+0.50,0);

\node[anchor=north west, inner sep=0pt] (robot) at (15.40,3.035)
  {\includegraphics[width=2.60cm]{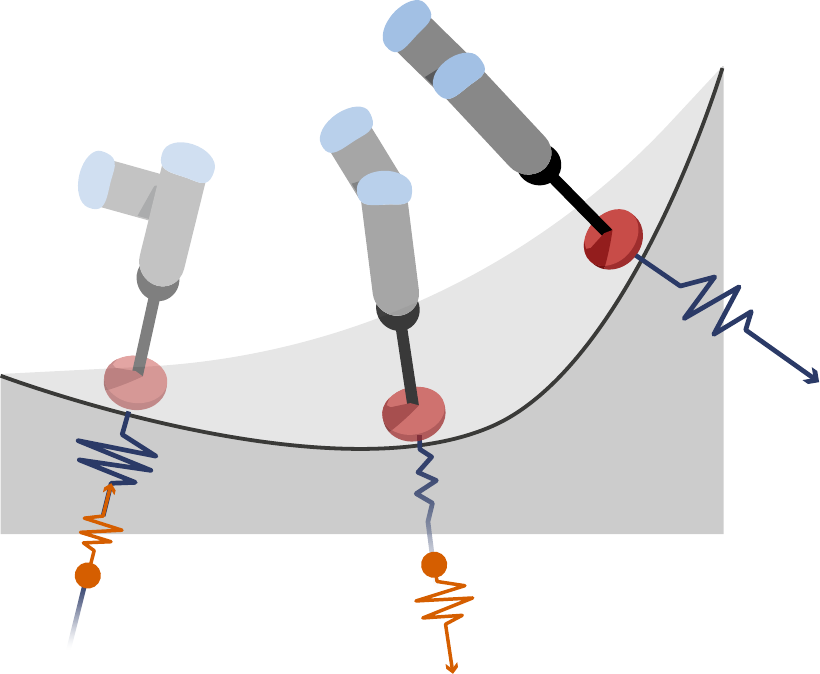}};
\begin{scope}[shift={(robot.north west)}, x=2.60cm, y=-2.139cm]
  \coordinate (cin) at (0.06,0.26);       %
  \coordinate (fb)  at (0.8833,0.70);     %
  \node[mth, anchor=west, font=\tiny, inner sep=0.5pt] at (0.545,0.70) {$k$};
  \node[mth, anchor=north, font=\scriptsize, text=ovAcc, inner sep=0pt] at (0.115,1.03) {$\hat{f}_n\!>\!f^\star$};
  \node[mth, anchor=north, font=\scriptsize, text=ovAcc, inner sep=0pt] at (0.560,1.03) {$\hat{f}_n\!<\!f^\star$};
\end{scope}
\draw[flow] (fdccE |- cin) -- (cin);

\def\yfb{0.00}
\draw[meas] (fb) -- (18.06,0 |- fb) -- (18.06,\yfb)
  -- (9.80,\yfb) -- (9.80,\yf-0.44);
\draw[meas] (9.80,\yfb) -- (1.00,\yfb) -- (1.00,0.55);
\fill[ovMeas] (9.80,\yfb) circle (1.3pt);
\node[mth, anchor=south west, text=ovMeas, inner sep=0pt] at (9.92,0.47)
  {\scriptsize measured force \footnotesize $\hat{f}_n$};

\def\yr{3.93}
\node[draw=ovAcc, fill=ovAcc!12, text=ovAcc, font=\footnotesize, rounded corners=0.21cm,
      minimum height=0.42cm, inner xsep=6pt] (fstar) at (8.85,\yr) {force setpoint $f^\star$};
\draw[acc] (fstar.west) -- (4.72,\yr) -- (4.72,\yf) -- (\cx,\yf);
\node[badge] at (4.72,0.5*\yr+0.5*\yt) {+INP};
\draw[acc] (fstar.east) -- (12.85,\yr) -- (12.85,\yt);
\node[badge] at (12.85,0.5*\yr+0.5*\yt) {+EL};

\end{tikzpicture}%
\caption{Overview of FORce-Targeted Execution (FORTE). \revd{A diffusion policy
maps images, the end-effector state, and the measured wrench to chunks of
Factored Contact Targets (FCT), in which the contact force $f_n$ is a separate
channel. At deployment, the execution layer (+EL) writes a setpoint $f^\star$
into this channel after sampling, or inpainting (+INP) optionally fixes it
during sampling. The layer runs at the policy rate of \SI{20}{\hertz}.} A second-order
filter keeps the pose reference continuous across action chunks, and an
integral admittance regulates the measured force \revd{$\hat{f}_n$} to
$f^\star$. \revd{The command $f_{\text{cmd}}$ is sent along the contact
direction $\bm{d}_f$ to the FDCC compliance controller (\SI{500}{\hertz}) as a
target wrench (+TW). In the contact sketch, the spring is the stiffness $k$
along $\bm{d}_f$. The force command presses the tool in when
$\hat{f}_n<f^\star$ and backs it off when $\hat{f}_n>f^\star$.}}
\label{fig:overview}
\end{figure*}

%% file: sections/4_experiments.tex
\input{figures_tex/box_flipping}
\input{tables_tex/box_base_results_table}

\section{Experiments}
\label{sec:experiments}

We evaluate FORTE on a UR3e with a wrist force/torque sensor. The policy runs
at \SI{20}{\hertz}, and actions are rendered by the FDCC compliance controller
\cite{b2} at \SI{500}{\hertz}.
Three seeds were trained per method.
\revd{Each box-flipping scenario with a force setpoint was evaluated with five
trials per seed (15 trials), and the counts of the other scenarios are given in
\cref{tab:geometry_support}. Each wiping condition was evaluated with 30
rollouts per setpoint, and each base policy with 60 rollouts. Success rates in
\cref{tab:geometry_support} and bend angles are reported as the mean and standard deviation over the three
seeds. Forces are reported as the mean and standard deviation over all rollouts
of a condition.}

\revd{We compare three base policies on two contact-rich tasks.} \revd{The test is
whether a setpoint moves the applied force to a requested value and holds it
there. Each base policy is evaluated as trained and with a force setpoint
$f^\star$, applied at deployment by the options below. A condition is named by
its base policy and its options, for example VT+EL.}

\begin{itemize}[leftmargin=*,topsep=2pt,itemsep=1pt,parsep=0pt]
\item \textbf{\revd{Base policies.}}
  \begin{itemize}[leftmargin=1.5em, topsep=1pt, itemsep=1pt, parsep=0pt]
  \item \textbf{DIPCOM} \revd{(Diffusion Policies for Compliant Manipulation)}~\cite{aburub2026learning}. A compliant diffusion
  policy~\cite{diffusionpolicy} over the end-effector pose and a uniform
  diagonal stiffness. Its stiffness is constant in both of our datasets, so any
  contact force it produces \revd{emerges} from the predicted positions.
  \item \textbf{VT}. An implicit virtual-target baseline in the style of
  ACP~\cite{acp}, predicting a reference pose, a virtual-target pose, and a
  stiffness. The desired force stays implicit in the offset between the two poses.
  \item \textbf{FCT}. \revd{The factored representation, sampled and executed
  without a setpoint.}
  \end{itemize}

\item \textbf{\revd{Setpoint options.}}
  \begin{itemize}[leftmargin=1.5em, topsep=1pt, itemsep=1pt, parsep=0pt]
  \item \textbf{\revd{+INP}}. \revd{Force inpainting during sampling
  (\cref{sec:selection}), for FCT only. Alone, it is executed as a pose offset
  without the execution layer.}
  \item \textbf{\revd{+EL}}. \revd{The execution layer of \cref{sec:execution}, which
  writes $f^\star$ into the force channel after sampling and regulates the
  measured force in closed loop. On VT and DIPCOM, the offset to the virtual
  target or to the commanded position is read as a factored action. Its
  direction gives $\bm{d}_f$, and $k$ times its length gives $f_n$.}
  \item \textbf{\revd{+TW}}. \revd{$f^\star$ is sent to the compliance controller as a
  target wrench, with neither inpainting nor the execution layer. The wrench acts along the
  direction given by the policy, which is $\bm{d}_f$ for FCT, the virtual-target
  offset for VT, and the commanded minus the measured position for DIPCOM.}
  \item \textbf{\revd{+EL+TW}}. \revd{The command of the execution layer is sent as the target
  wrench instead of as a pose offset.}
  \item \revd{\textbf{FORTE} (FCT+EL+TW). The complete method.}
  \end{itemize}
\end{itemize}

\revd{The in-contact mean force is} the time average of
the measured $|\bm{F}|$ over samples above a \SI{3}{\newton} contact threshold.
\revd{A rollout was aborted if the filtered force norm exceeded \SI{70}{\newton} or
the torque norm exceeded \SI{10}{\newton\meter} at any \SI{20}{\hertz} control
step.} \revd{This limit is applied by the environment, separately from the bounds
of the execution layer (\cref{sec:execution}).}
\input{tables_tex/box_heavy_grid}

\input{tables_tex/box_fragile_grid}
\subsection{Box Flipping}
\label{sec:box}
The task is to flip a box by pivoting it against a fixture with a point contact (\cref{fig:box_flip}).
The applied force decides whether the \revd{object} pivots or \revd{deforms}.
Each method was trained on 300
demonstration episodes collected on five objects.

\noindent\textbf{Test scenarios.} Six scenarios are used along two axes.
\emph{Geometry and support} vary the contact while the required force stays inside the
demonstrated range. The cases are \underline{trained items} (nominal), an \underline{unstable fixture}
(not bolted to the table), a \underline{disturbed case} (neither the fixture nor the ground
support is fixed, both slip, and the object starts \SI{2}{\centi\meter} ahead
of the support), and \underline{unseen items}. \emph{Required-force} cases leave the demonstrated range in opposite
directions. \revd{The setpoints were chosen by hand from the press of the base
policies. The \underline{heavy payload} scenario loads a box with \SI{1}{\kilogram},
above any demonstrated weight. It uses a setpoint of \SI{25}{\newton}. The
\underline{fragile object} scenario places a deformable object under the pivot. It uses
a setpoint of \SI{3}{\newton} to reduce the load on the object.}

\noindent\textbf{Results.}
\cref{tab:geometry_support} reports the geometry and support scenarios. FCT
matches or beats VT in every case, including unseen items, and both stay far
above DIPCOM. \revd{\cref{tab:box_heavy,tab:box_fragile} report the
required-force scenarios. A flip counts as a success, and $\bar f$ is the mean
force over the press phase.}\footnote{The longest contiguous stretch in which
$|\bm{F}|$ exceeds half the rollout's 90th-percentile force.} \revd{On the fragile
object, the peak bend angle is annotated by hand on the trials that flipped
($0^\circ$ is no deformation, see \cref{fig:box_bend}).}

\input{figures_tex/box_bend_figure}

\revd{On the heavy payload, DIPCOM loses contact as soon as the fixture moves,
and VT and FCT press at 14 to \SI{16}{\newton} and stall
(\cref{fig:heavy_payload}), with one flip in 30 trials. A target wrench of \SI{25}{\newton} (+TW)
flips at most 6 of 15 trials for any policy, and none with FCT at a press of
\SI{22.5}{\newton}. With the execution layer (+EL+TW), all three policies press
within \SI{1.1}{\newton} of the setpoint, but only FORTE flips all 15 trials,
against 7/15 for VT and 4/15 for DIPCOM. Inpainting also flips all 15 trials, but
without the execution layer it undershoots to \SI{20.1}{\newton}.}

\revd{On the fragile object, VT and FCT flip at about \SI{21}{\newton} without a
setpoint and bend the object by $62.9^\circ$ and $40.2^\circ$, respectively. At
\SI{3}{\newton}, the FCT conditions flip 13 to 15 of 15 trials, and FORTE
presses at \SI{4.0}{\newton} and reduces the bend to $17.8^\circ$. Without the
execution layer, the press overshoots to \SI{6.9}{\newton} with the target wrench and to
\SI{6.4}{\newton} with inpainting. VT flips at most 5 of 15 trials under any
setpoint option, and most of its failed trials time out without pivoting the
object. DIPCOM+TW overshoots to \SI{13.6}{\newton} and bends the object by
$42.8^\circ$. With the execution layer, DIPCOM holds \SI{3.0}{\newton} but flips none of
15 trials. The FCT conditions do not differ in bend beyond the spread over seeds.}
\input{figures_tex/heavy_box_flipping}

\subsection{Bimodal Surface Wiping}
\label{sec:wipe}
The task is to wipe ink marks from an irregular curved sink surface. The sponge
makes an area contact. The same
task was demonstrated with two force strategies, 50 episodes each, and the
intended strategy is paired with the marker color, so the cue is visible in the
observation (\cref{fig:sink_wipe}). Black marks were wiped firmly at \revd{an in-contact mean of} about \SI{31.1}{\newton} and
colorful marks lightly at \SI{10.1}{\newton} (\cref{fig:force_profiles}).
\revd{Ink is removed at both demonstrated forces, so coverage does not reward a
particular force and drops only when the motion no longer sweeps the marks.}

\noindent\textbf{Test scenarios.} Every policy is evaluated on both scenes
\revd{(black and colorful marks)}.
\revd{The base policies are first run without a setpoint ($f^\star$ -- in
\cref{tab:wipe}). Each condition is then run at two setpoints chosen by hand,
$f^\star = \SI{15}{\newton}$ between the two demonstrated forces and
$f^\star = \SI{35}{\newton}$ above the firm one.} Each setpoint is
applied both to the scene it matches and to the scene it contradicts, a pairing
the demonstrations never contain.

\noindent\textbf{Results.}
\revd{\cref{tab:wipe} reports the coverage and the plateau force of each
condition. Coverage is the wiped percentage from aligned before and after
images, and the plateau is the middle 30--70\,\% of the contact span, which excludes
the onset and breakaway ramps. Without a setpoint, every policy wipes more than
96\,\% of the ink, but none follows the visual cue, and the policies apply between 23.7 and
\SI{36.3}{\newton} on both scenes, between the two demonstrated forces or above
both.}

\input{tables_tex/wipe_results_table}

\revd{With the execution layer, the setpoint is reached by all three policies.
Under +EL+TW, each of them holds the plateau within \SI{0.3}{\newton} of
\SI{15}{\newton}, and FCT and VT hold \SI{35.3}{\newton} at the firm setpoint.
Coverage separates them, and at \SI{15}{\newton}, FORTE wipes 99.5\,\%, VT
90.1\,\%, and DIPCOM 61.8\,\%. FCT also wipes the most under the other two
options at this setpoint.}

\revd{The coverage gap between FCT and VT is largest without the execution layer. VT+TW presses at
\SI{15.4}{\newton} but wipes only 54.1\,\%, against 97.1\,\% for FCT+TW. In
VT+TW, the sponge travels \SI{0.11}{\meter} over the surface while in contact,
against \SI{0.25}{\meter} for FCT+TW.
Two of the three VT
checkpoints stay below 50\,\% coverage. At \SI{35}{\newton}, close to the
\SI{36.3}{\newton} that VT applies by itself, VT+TW wipes 97.7\,\%. DIPCOM+TW
overshoots both setpoints, and the \SI{70}{\newton} force limit aborted 33 of its
60 rollouts.}

\revd{FORTE follows the setpoint regardless of the cue, and it holds both setpoints within
\SI{0.4}{\newton} on each scene. Its plateau is \SI{15.3}{\newton} on the black
scene under the light setpoint and \SI{35.4}{\newton} on the colorful scene
under the firm one, within \SI{0.1}{\newton} of the matched pairings. Within the plateau, the force
varies by \SI{0.5}{\newton} (standard deviation within a rollout), against 2.8
and \SI{6.3}{\newton} for the light and firm demonstrations. With the execution layer, inpainting gives
the same result as the override, with 98.0\,\% coverage and a plateau of
\SI{15.3}{\newton} at the light setpoint. Without the execution layer, it wipes
99.4\,\% but plateaus at \SI{16.2}{\newton}.}

\input{figures_tex/sink_wipe_tease}

\input{figures_tex/force_profiles_figure}

%% file: figures_tex/box_flipping.tex
\begin{figure}[t]
\centering
\includegraphics[width=0.95\linewidth]{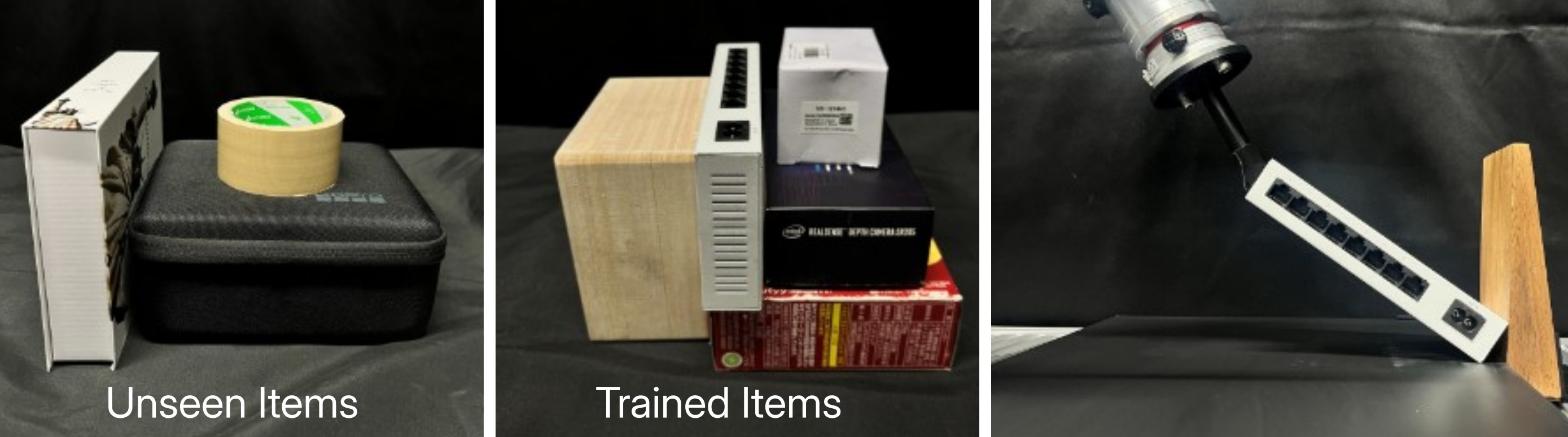}
\vspace{-2mm}
\caption{Box flipping. The robot presses the object against a fixture until it
pivots. Training objects are in the middle, unseen objects on the left.}
\label{fig:box_flip}
\figuretotextspace
\end{figure}

%% file: tables_tex/box_base_results_table.tex
\begin{table}[t]
\caption{\revd{Box flipping under varying geometry and support. Success rate (\%), mean and standard deviation over three seeds. $n$: trials per policy.}}
\centering
\scriptsize
\label{tab:geometry_support}
\begin{tabular}{lcccc}
\hline
           & \multicolumn{4}{c}{Success Rate (\%)}                                                                          \\ \hline
Base       & Trained                    & Unstable                    & Disturbed                  & Unseen                     \\
Policy     & ($n=60$)                   & ($n=30$)                    & ($n=30$)                   & ($n=18$)                   \\ \hline
DIPCOM     & $25.0 \pm 13.2$            & $20.0 \pm 17.3$             & $36.7 \pm 20.8$            & $16.7 \pm 28.9$            \\
VT         & $86.7 \pm 2.9$             & $93.3 \pm 11.5$             & $76.7 \pm 11.5$            & $77.8 \pm 19.2$            \\
FCT & $\mathbf{98.3 \pm 2.9}$    & $\mathbf{100.0 \pm 0.0}$    & $\mathbf{86.7 \pm 15.3}$   & $\mathbf{88.9 \pm 19.2}$   \\ \hline
\end{tabular}
\figuretotextspace
\end{table}

%% file: tables_tex/box_heavy_grid.tex
\begin{table}[t]
\centering
\scriptsize
\setlength{\tabcolsep}{2.6pt}
\caption{\revd{Heavy payload, $f^\star=\SI{25}{\newton}$. Policy only: no $f^\star$, except FCT+INP. $n$: flips out of 15. $\bar f$: press force (N). Bold: most flips, nearest force. Shaded: FORTE.}}
\label{tab:box_heavy}
\begin{tabular}{l cc cc cc cc}
\toprule
 & \multicolumn{2}{c}{Policy only} & \multicolumn{2}{c}{+TW} & \multicolumn{2}{c}{+EL} & \multicolumn{2}{c}{+EL+TW} \\
\cmidrule(lr){2-3}\cmidrule(lr){4-5}\cmidrule(lr){6-7}\cmidrule(lr){8-9}
Policy & $n$ & $\bar f$ & $n$ & $\bar f$ & $n$ & $\bar f$ & $n$ & $\bar f$ \\
\midrule
DIPCOM & $0$ & $2.8{\pm}0.4$ & $6$ & $17.2{\pm}16.4$ & $7$ & $24.5{\pm}1.1$ & $4$ & $23.9{\pm}1.5$ \\
VT & $1$ & $16.2{\pm}8.2$ & $1$ & $20.8{\pm}0.7$ & $12$ & $24.8{\pm}0.2$ & $7$ & $24.5{\pm}0.3$ \\
FCT & $0$ & $14.4{\pm}7.1$ & $0$ & $22.5{\pm}0.3$ & $14$ & $24.1{\pm}0.7$ & \cellcolor{black!10}$\mathbf{15}$ & \cellcolor{black!10}$\mathbf{24.7}{\pm}\mathbf{0.2}$ \\
FCT+INP & $\mathbf{15}$ & $20.1{\pm}0.5$ & \multicolumn{2}{c}{--} & $\mathbf{15}$ & $24.1{\pm}0.3$ & $\mathbf{15}$ & $24.5{\pm}0.2$ \\
\bottomrule
\end{tabular}

\figuretotextspace
\end{table}

%% file: tables_tex/box_fragile_grid.tex
\begin{table*}[t]
\centering
\scriptsize
\setlength{\tabcolsep}{3.4pt}
\caption{\revd{Fragile object, $f^\star=\SI{3}{\newton}$. Policy only: no setpoint, except FCT+INP. $n$: flips out of 15. Bold: most flips, then nearest force and least bend. Shaded: FORTE.}}
\label{tab:box_fragile}
\begin{tabular}{l ccc ccc ccc ccc}
\toprule
 & \multicolumn{3}{c}{Policy only} & \multicolumn{3}{c}{+TW} & \multicolumn{3}{c}{+EL} & \multicolumn{3}{c}{+EL+TW} \\
\cmidrule(lr){2-4}\cmidrule(lr){5-7}\cmidrule(lr){8-10}\cmidrule(lr){11-13}
Policy & $n$ $\uparrow$ & $\bar f$ (N) & Bend ($^\circ$) $\downarrow$ & $n$ $\uparrow$ & $\bar f$ (N) & Bend ($^\circ$) $\downarrow$ & $n$ $\uparrow$ & $\bar f$ (N) & Bend ($^\circ$) $\downarrow$ & $n$ $\uparrow$ & $\bar f$ (N) & Bend ($^\circ$) $\downarrow$ \\
\midrule
DIPCOM & $10$ & $11.7{\pm}8.9$ & $46.7{\pm}4.6$ & $11$ & $13.6{\pm}6.8$ & $42.8{\pm}13.2$ & $0$ & $3.0{\pm}0.1$ & -- & $0$ & $3.1{\pm}0.1$ & -- \\
VT & $15$ & $20.5{\pm}3.4$ & $62.9{\pm}6.4$ & $5$ & $8.5{\pm}2.5$ & $14.4{\pm}0.3$ & $0$ & $5.3{\pm}0.5$ & -- & $2$ & $7.0{\pm}1.6$ & $12.6$ \\
FCT & $15$ & $21.7{\pm}3.0$ & $40.2{\pm}2.8$ & $\mathbf{15}$ & $6.9{\pm}2.1$ & $15.9{\pm}2.5$ & $\mathbf{15}$ & $4.8{\pm}1.3$ & $14.7{\pm}1.8$ & \cellcolor{black!10}$\mathbf{15}$ & \cellcolor{black!10}$\mathbf{4.0}{\pm}\mathbf{0.7}$ & \cellcolor{black!10}$17.8{\pm}8.6$ \\
FCT+INP & $\mathbf{15}$ & $6.4{\pm}1.6$ & $18.7{\pm}5.3$ & \multicolumn{3}{c}{--} & $13$ & $4.1{\pm}0.9$ & $16.1{\pm}6.2$ & $\mathbf{15}$ & $\mathbf{4.0}{\pm}\mathbf{0.5}$ & $\mathbf{13.8}{\pm}\mathbf{5.8}$ \\
\bottomrule
\end{tabular}

\figuretotextspace
\end{table*}

%% file: figures_tex/box_bend_figure.tex
\begin{figure}[t]
\centering
\includegraphics[width=\linewidth]{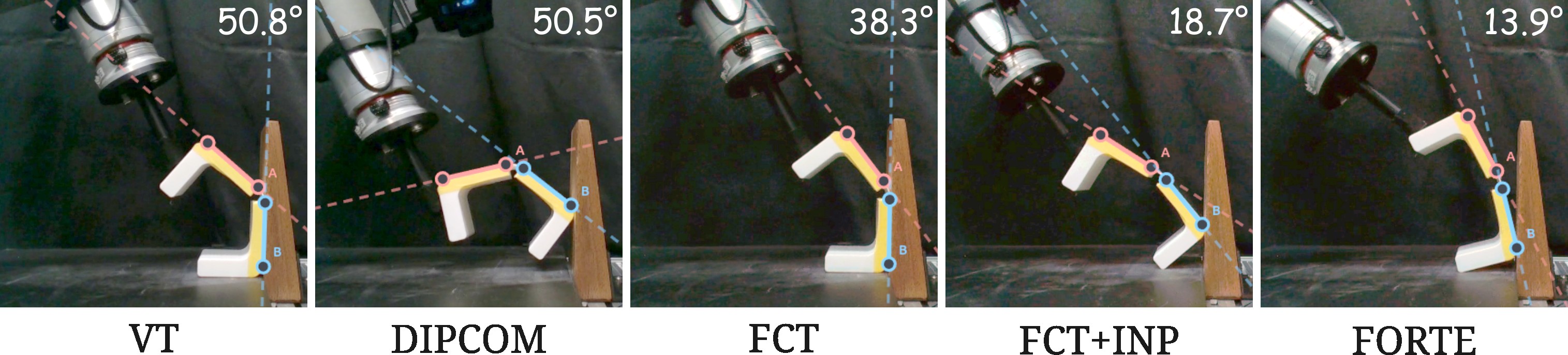}
\vspace{-6mm}
\caption{\revd{The fragile object at the peak of a flip, for one representative trial
per method, ordered by bend angle. VT, DIPCOM, and FCT run without a setpoint,
and FCT+INP and FORTE at $f^\star=\SI{3}{\newton}$. The two annotated lines are
the hand-marked directions of the two plate halves.}}
\label{fig:box_bend}
\figuretotextspace
\end{figure}

%% file: figures_tex/heavy_box_flipping.tex
\begin{figure}[t]
\centering
\includegraphics[width=\linewidth]
{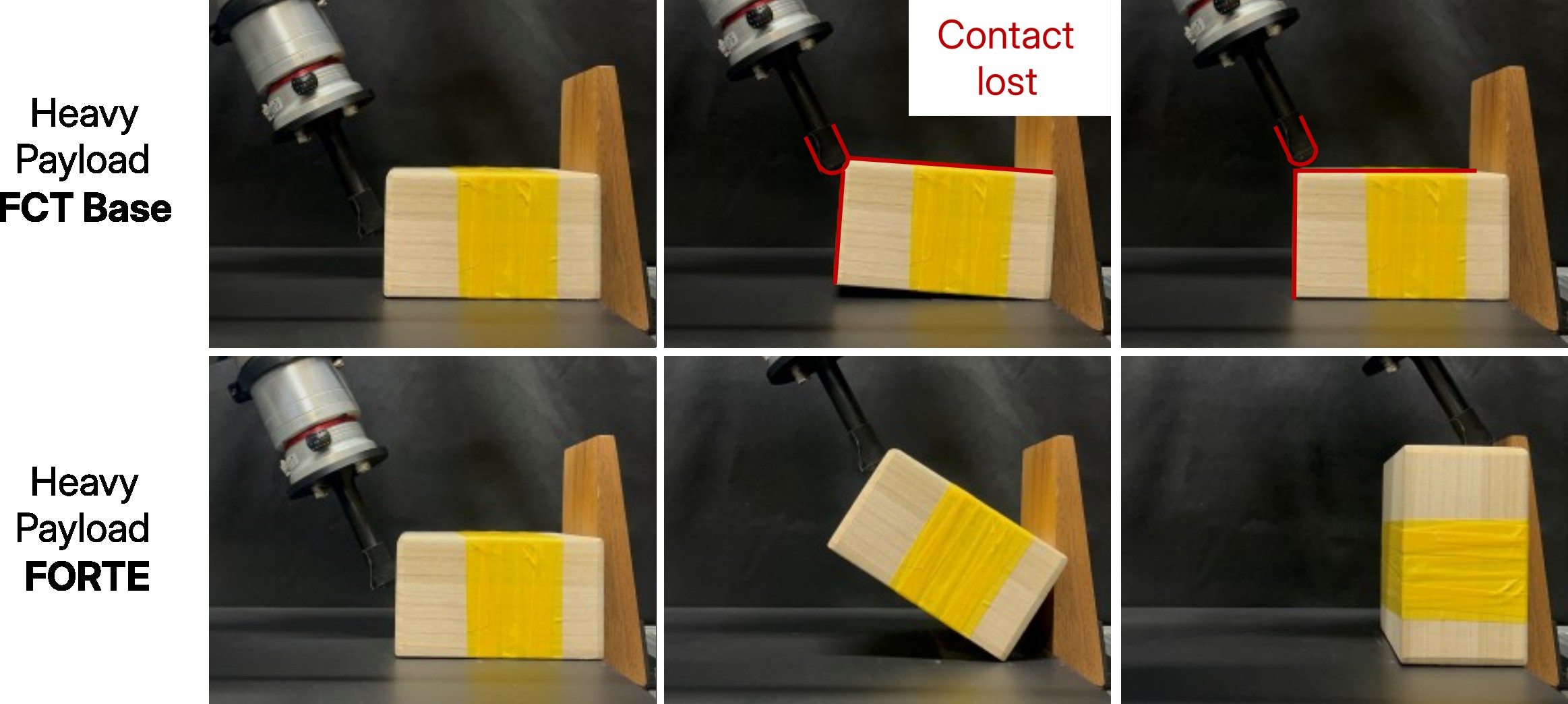}
\vspace{-6mm}
\caption{\textbf{Heavy payload.} A \SI{1}{\kilogram} load exceeds the demonstrated
range. \revd{Without a setpoint, FCT stalls with the box partly tilted and loses
contact. The same checkpoint with FORTE at $f^\star=\SI{25}{\newton}$ keeps contact
and flips it.}}
\label{fig:heavy_payload}
\figuretotextspace
\end{figure}

%% file: tables_tex/wipe_results_table.tex
\begin{table*}[t]
\centering
\scriptsize
\setlength{\tabcolsep}{3pt}
\caption{\revd{Sink wiping. Cov.: coverage (\%). $\bar f_\mathrm{pl}$: plateau force (N). $f^\star$ --: no setpoint. Bold: best coverage per column. Shaded: FORTE. $^\S$Includes force-limit aborts.}}
\label{tab:wipe}
\begin{tabular}{l cccccc cccc cccc cccc}
\toprule
 & \multicolumn{6}{c}{Policy only} & \multicolumn{4}{c}{+TW} & \multicolumn{4}{c}{+EL} & \multicolumn{4}{c}{+EL+TW} \\
\cmidrule(lr){2-7}\cmidrule(lr){8-11}\cmidrule(lr){12-15}\cmidrule(lr){16-19}
 & \multicolumn{3}{c}{Cov.\ (\%)} & \multicolumn{3}{c}{$\bar f_\mathrm{pl}$ (N)} & \multicolumn{2}{c}{Cov.\ (\%)} & \multicolumn{2}{c}{$\bar f_\mathrm{pl}$ (N)} & \multicolumn{2}{c}{Cov.\ (\%)} & \multicolumn{2}{c}{$\bar f_\mathrm{pl}$ (N)} & \multicolumn{2}{c}{Cov.\ (\%)} & \multicolumn{2}{c}{$\bar f_\mathrm{pl}$ (N)} \\
Policy \hfill $f^\star$ (N) & -- & 15 & 35 & -- & 15 & 35 & 15 & 35 & 15 & 35 & 15 & 35 & 15 & 35 & 15 & 35 & 15 & 35 \\
\midrule
DIPCOM & $96.5$ &  &  & $23.7$ &  &  & $75.9^\S$ & $38.0^\S$ & $52.9$ & $40.1$ & $46.7$ & $66.1$ & $15.1$ & $35.0$ & $61.8$ & $75.6$ & $15.1$ & $33.7$ \\
VT & $99.1$ &  &  & $36.3$ &  &  & $54.1$ & $\mathbf{97.7}$ & $15.4$ & $34.3$ & $75.1$ & $99.1$ & $15.0$ & $35.2$ & $90.1$ & $\mathbf{100.0}$ & $15.3$ & $35.3$ \\
FCT & $99.8$ &  &  & $30.4$ &  &  & $\mathbf{97.1}$ & $97.5$ & $15.0$ & $34.5$ & $93.0$ & $\mathbf{100.0}$ & $15.6$ & $35.6$ & \cellcolor{black!10}$\mathbf{99.5}$ & \cellcolor{black!10}$\mathbf{100.0}$ & \cellcolor{black!10}$15.3$ & \cellcolor{black!10}$35.3$ \\
FCT+INP &  & $99.4$ & $100.0$ &  & $16.2$ & $34.9$ & \multicolumn{4}{c}{--} & $\mathbf{96.9}$ & $99.9$ & $15.8$ & $35.5$ & $98.0$ & $99.7$ & $15.3$ & $35.3$ \\
\bottomrule
\end{tabular}

\figuretotextspace
\end{table*}

%% file: figures_tex/sink_wipe_tease.tex
\begin{figure}[t]
\centering
\includegraphics[width=0.9\linewidth]
{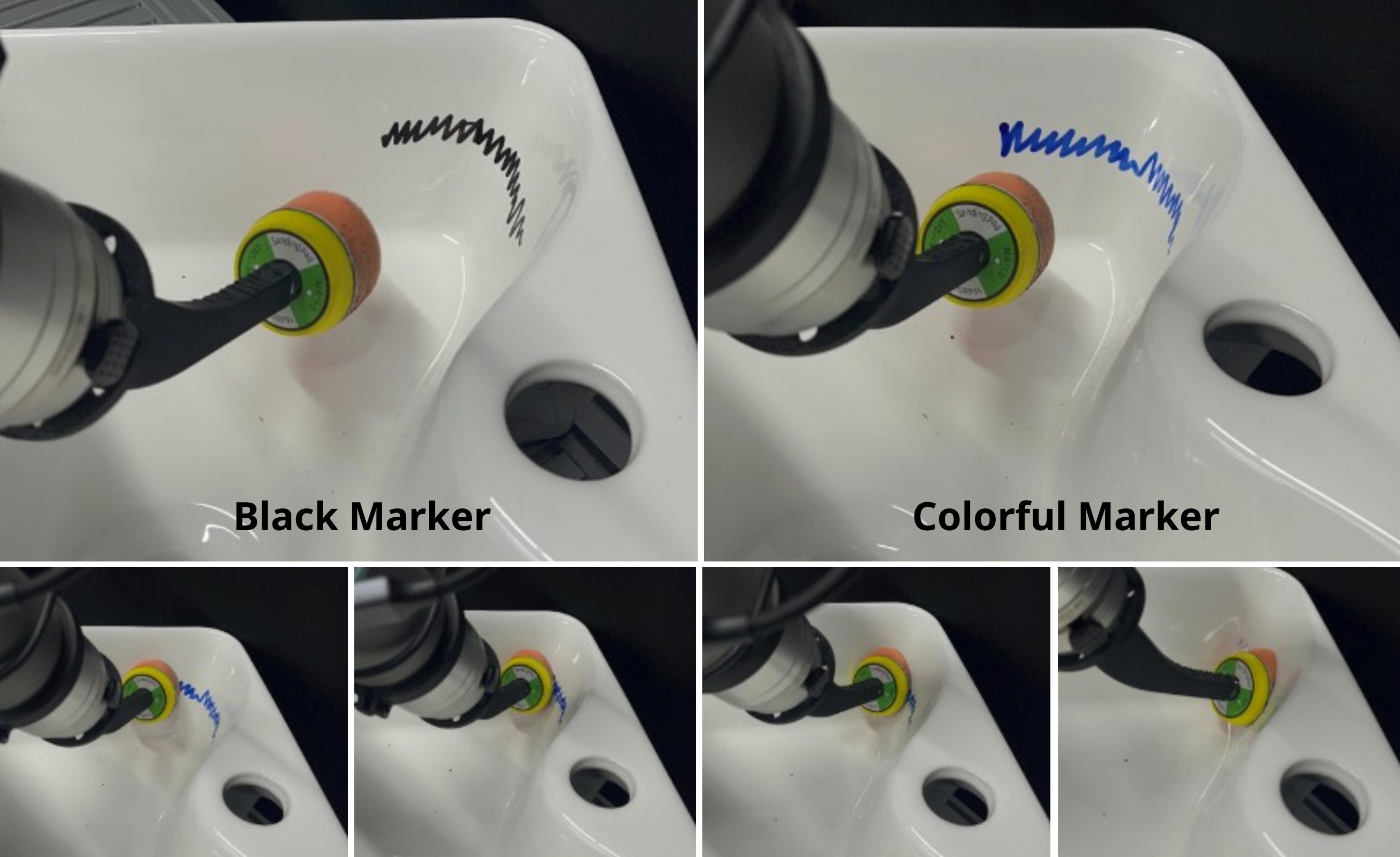}
\vspace{-4mm}
\caption{\textbf{Bimodal surface wiping.} Ink marks on an irregular sink.
Black \revd{marks} were wiped firmly and colorful \revd{marks} lightly.}
\label{fig:sink_wipe}
\end{figure}

%% file: figures_tex/force_profiles_figure.tex
\begin{figure}[t]
\centering
\includegraphics[width=\linewidth]{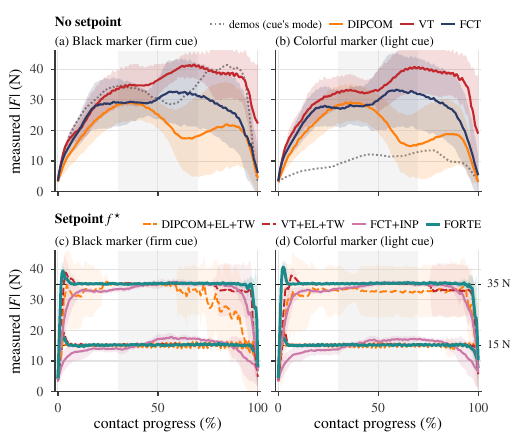}
\vspace{-6mm}
\caption{\revd{Measured $|\bm{F}|$ across the wiping stroke on each scene, pooled over
three seeds and resampled onto a common contact-progress axis. Lines are means,
ribbons are one standard deviation, and the shaded column is the plateau of
\cref{tab:wipe}. (a,~b)~The base policies without a setpoint, with the
demonstrations of the strategy that the cue asks for. (c,~d)~The same scenes with FORTE at
$f^\star=15$ and \SI{35}{\newton}, against DIPCOM and VT under the same
execution layer (+EL+TW) and against FCT+INP. Apart from DIPCOM at \SI{35}{\newton},
the profiles of each row barely change between the two scenes.}}
\label{fig:force_profiles}
\figuretotextspace
\end{figure}

%% file: sections/5_discussion.tex
\section{Discussion}
\label{sec:discussion}

\revd{Factoring the action does not cost task success, as FCT matches or beats
VT in every geometry and support scenario. The force scenarios then separate two
requirements. First, the force has to be set. Without a setpoint, no policy
flips more than one heavy-payload trial and every policy bends the fragile
object, while the same FCT weights
succeed once a setpoint is given at deployment. Second, the setpoint has to be
applied without changing the motion. With the same layer and the same press
(+EL+TW), only FCT flips every heavy-payload trial, and at \SI{3}{\newton} VT
flips at most 5 of 15 trials under every option. In VT, the force and the motion share the offset, so
lowering the force also changes the pivoting motion. }

\revd{Without the integral feedback of the execution layer, the target wrench alone (+TW) flips no heavy-payload trial with FCT and overshoots on the
fragile object. Inpainting is an alternative way to write the setpoint, and with
the layer it matches FORTE. Executed as a pose offset without the layer, it flips
every trial but misses the setpoint in both scenarios. Thus, the layer makes the
press accurate, but it does not raise the success rate over inpainting.}

\revd{On wiping, the policies do not select the demonstrated strategy from a
visible cue. Every base policy lands between the two demonstrated strategies or above
both, on either scene (\cref{fig:force_profiles}a,~b). Each checkpoint applies a
force level of its own, and the marker color changes it by at most
\SI{1.1}{\newton}.}

\revd{With a setpoint, the force of FORTE no longer depends on the cue
(\cref{fig:force_profiles}c,~d), and the setpoint does not select a demonstrated
strategy either, since \SI{15}{\newton} lies between the two strategies and
\SI{35}{\newton} above both. It sets the level directly. As on box flipping, lowering the force in VT
also changes the motion, here the sweep of the sponge, and at \SI{15}{\newton}
VT loses coverage with the target wrench or with the layer alone, while FCT
stays at or above 93\,\%.}

\revd{One limitation of the execution layer is that it regulates the press but
not its transient peaks. Under FORTE at \SI{3}{\newton}, the force still peaks
at \SI{12.8}{\newton} on average, which may cause the remaining bend.
Additionally, the setpoints were chosen by hand from the press of the base
policies.}

\revd{Another limitation is the medium of the wiping evaluation}, since ink is cleared at
both \SI{15}{\newton} and \SI{35}{\newton}. A viscous residue or a sanding task
would make the outcome itself depend on the force, and we did not evaluate
those media.

An interesting avenue for future research is closed-loop \revd{setpoint adaptation}, \revd{in
which a detected stall raises} the setpoint during execution, with the same checkpoint.

%% file: sections/6_conclusions.tex
\section{Conclusion}
\label{sec:conclusion}

We presented FORce-Targeted Execution (FORTE). Our proposed method sets a
contact-force setpoint at deployment and regulates the measured force in closed
loop through a Cartesian compliance controller. \revd{FORTE uses Factored Contact
Targets (FCT), whose force channel is labeled in newtons and kept separate from
the motion, so the setpoint can be written into it after sampling or,
optionally, during sampling by inpainting.} Additionally, a closed-loop execution
layer drives the measured force to the setpoint, since \revd{a setpoint applied
without integral feedback} leaves a surface-dependent error.

Experimental validation was performed on a UR3e robot with a wrist force/torque
sensor. The two tasks were wiping an irregular sink surface and pivoting a box. On
the geometry and support trials, FCT matches or exceeds an implicit
virtual-target baseline in all four cases. \revd{Under a heavy payload, a setpoint of
\SI{25}{\newton} raises the success rate from 0/15 to 15/15, against 0/15 when
it is sent as a target wrench without the execution layer. On a fragile object, a setpoint of
\SI{3}{\newton} flips 15/15 trials and reduces the bend from $40.2^\circ$ to
$17.8^\circ$.}
\revd{FORTE wipes the same scene at \SI{15}{\newton} or \SI{35}{\newton},
regardless of the visual cue, and its mean force over the middle of the stroke
stays within \SI{0.4}{\newton} of either setpoint.}

%% file: main.bbl
\begin{thebibliography}{10}
\providecommand{\url}[1]{#1}
\csname url@samestyle\endcsname
\providecommand{\newblock}{\relax}
\providecommand{\bibinfo}[2]{#2}
\providecommand{\BIBentrySTDinterwordspacing}{\spaceskip=0pt\relax}
\providecommand{\BIBentryALTinterwordstretchfactor}{4}
\providecommand{\BIBentryALTinterwordspacing}{\spaceskip=\fontdimen2\font plus
\BIBentryALTinterwordstretchfactor\fontdimen3\font minus
  \fontdimen4\font\relax}
\providecommand{\BIBforeignlanguage}[2]{{%
\expandafter\ifx\csname l@#1\endcsname\relax
\typeout{** WARNING: IEEEtran.bst: No hyphenation pattern has been}%
\typeout{** loaded for the language `#1'. Using the pattern for}%
\typeout{** the default language instead.}%
\else
\language=\csname l@#1\endcsname
\fi
#2}}
\providecommand{\BIBdecl}{\relax}
\BIBdecl

\bibitem{b4}
C.~C. Beltran-Hernandez, D.~Petit, I.~G. Ramirez-Alpizar, and K.~Harada,
  ``Variable compliance control for robotic peg-in-hole assembly: A
  deep-reinforcement-learning approach,'' \emph{Appl. Sci.}, vol.~10, no.~19,
  p. 6923, 2020.

\bibitem{b3}
C.~C. Beltran-Hernandez \emph{et~al.}, ``Learning force control for
  contact-rich manipulation tasks with rigid position-controlled robots,''
  \emph{RAL}, vol.~5, no.~4, pp. 5709--5716, 2020.

\bibitem{hogan}
N.~Hogan, ``Impedance control: An approach to manipulation: Part {I}--{III},''
  \emph{J. Dyn. Syst. Meas. Control}, vol. 107, no.~1, pp. 1--24, 1985.

\bibitem{b2}
S.~Scherzinger, A.~Roennau, and R.~Dillmann, ``Forward dynamics compliance
  control ({FDCC}): A new approach to {C}artesian compliance for robotic
  manipulators,'' in \emph{IROS}, 2017, pp. 4568--4575.

\bibitem{b5}
W.~Si, N.~Wang, and C.~Yang, ``A review on manipulation skill acquisition
  through teleoperation-based learning from demonstration,'' \emph{Cogn.
  Comput. Syst.}, vol.~3, no.~1, pp. 1--16, 2021.

\bibitem{diffusionpolicy}
C.~Chi \emph{et~al.}, ``Diffusion policy: Visuomotor policy learning via action
  diffusion,'' \emph{IJRR}, vol.~44, no. 10-11, pp. 1684--1704, 2025.

\bibitem{d3il}
X.~Jia \emph{et~al.}, ``Towards diverse behaviors: A benchmark for imitation
  learning with human demonstrations,'' in \emph{ICLR}, 2024.

\bibitem{zhai2025vfp}
X.~Zhai, Q.~Zhao, Q.~Yu, and C.~Hao, ``{VFP}: Variational flow-matching policy
  for multi-modal robot manipulation,'' \emph{arXiv preprint arXiv:2508.01622},
  2025.

\bibitem{xue2025reactive}
H.~Xue \emph{et~al.}, ``Reactive diffusion policy: Slow-fast visual-tactile
  policy learning for contact-rich manipulation,'' in \emph{RSS}, 2025.

\bibitem{acp}
Y.~Hou \emph{et~al.}, ``Adaptive compliance policy: Learning approximate
  compliance for diffusion guided control,'' in \emph{ICRA}, 2025, pp.
  4829--4836.

\bibitem{repaint}
A.~Lugmayr \emph{et~al.}, ``{RePaint}: Inpainting using denoising diffusion
  probabilistic models,'' in \emph{CVPR}, 2022, pp. 11\,451--11\,461.

\bibitem{diffuser}
M.~Janner, Y.~Du, J.~B. Tenenbaum, and S.~Levine, ``Planning with diffusion for
  flexible behavior synthesis,'' in \emph{ICML}, 2022.

\bibitem{buchli}
J.~Buchli, F.~Stulp, E.~Theodorou, and S.~Schaal, ``Learning variable impedance
  control,'' \emph{IJRR}, vol.~30, no.~7, pp. 820--833, 2011.

\bibitem{dmp}
A.~J. Ijspeert \emph{et~al.}, ``Dynamical movement primitives: Learning
  attractor models for motor behaviors,'' \emph{Neural Comput.}, vol.~25,
  no.~2, pp. 328--373, 2013.

\bibitem{saveriano}
M.~Saveriano, F.~J. Abu-Dakka, A.~Kramberger, and L.~Peternel, ``Dynamic
  movement primitives in robotics: A tutorial survey,'' \emph{IJRR}, vol.~42,
  no.~13, pp. 1133--1184, 2023.

\bibitem{pastor}
P.~Pastor, L.~Righetti, M.~Kalakrishnan, and S.~Schaal, ``Online movement
  adaptation based on previous sensor experiences,'' in \emph{IROS}, 2011, pp.
  365--371.

\bibitem{kronander}
K.~Kronander and A.~Billard, ``Passive interaction control with dynamical
  systems,'' \emph{RAL}, vol.~1, no.~1, pp. 106--113, 2016.

\bibitem{li2025elastic}
T.~Li, S.~Sun, S.~S. Aditya, and N.~Figueroa, ``Elastic motion policy: An
  adaptive dynamical system for robust and efficient one-shot imitation
  learning,'' in \emph{IROS}, 2025, pp. 9846--9853.

\bibitem{he2025foar}
Z.~He \emph{et~al.}, ``{FoAR}: Force-aware reactive policy for contact-rich
  robotic manipulation,'' \emph{RAL}, vol.~10, no.~6, pp. 5625--5632, 2025.

\bibitem{chen2026implicitrdp}
W.~Chen \emph{et~al.}, ``{ImplicitRDP}: An end-to-end visual-force diffusion
  policy with structural slow-fast learning,'' \emph{RAL}, vol.~11, no.~8, pp.
  10\,010--10\,017, 2026.

\bibitem{dexforce}
C.~Chen \emph{et~al.}, ``{DexForce}: Extracting force-informed actions from
  kinesthetic demonstrations for dexterous manipulation,'' \emph{RAL}, vol.~10,
  no.~6, pp. 6416--6423, 2025.

\bibitem{flowforce}
T.~Li, Y.~Li, Z.~Zhang, and N.~Figueroa, ``Flow with the force field: Learning
  {3D} compliant flow matching policies from force and demonstration-guided
  simulation data,'' \emph{arXiv preprint arXiv:2510.02738}, 2025.

\bibitem{clark2026multisensory}
J.~Clark \emph{et~al.}, ``Multisensory continual learning: Adapting pretrained
  visuomotor policies to force,'' \emph{arXiv preprint arXiv:2606.30988}, 2026.

\bibitem{liu2025forcemimic}
W.~Liu \emph{et~al.}, ``{ForceMimic}: Force-centric imitation learning with
  force-motion capture system for contact-rich manipulation,'' in \emph{ICRA},
  2025, pp. 1105--1112.

\bibitem{xu2026compliant}
X.~Xu, Y.~Hou, Z.~Liu, and S.~Song, ``Compliant residual {DAgger}: Improving
  real-world contact-rich manipulation with human corrections,''
  \emph{NeurIPS}, vol.~38, pp. 139\,559--139\,581, 2025.

\bibitem{jang2026wt}
J.~Jang \emph{et~al.}, ``{WT-UMI}: Tactile-based whole-body manipulation via
  force-supervised contact-aware planning,'' \emph{arXiv preprint
  arXiv:2606.13232}, 2026.

\bibitem{li2025hybrid}
Y.~Li \emph{et~al.}, ``A hybrid framework using diffusion policy and residual
  {RL} for force-sensitive robotic manipulation,'' \emph{RAL}, vol.~10, no.~10,
  pp. 10\,266--10\,273, 2025.

\bibitem{ji2026dreaming}
G.~Ji, T.~Li, D.~Suh, and N.~Figueroa, ``Dreaming the sound of contact:
  Leveraging video and audio generation for zero-shot force-aware
  manipulation,'' in \emph{ICRA Workshop Manipulation Robustness}, 2026.

\bibitem{decisiondiffuser}
A.~Ajay \emph{et~al.}, ``Is conditional generative modeling all you need for
  decision-making?'' in \emph{ICLR}, 2023.

\bibitem{wang2025inference}
Y.~Wang \emph{et~al.}, ``Inference-time policy steering through human
  interactions,'' in \emph{ICRA}, 2025, pp. 15\,626--15\,633.

\bibitem{noseworthy2025forge}
M.~Noseworthy \emph{et~al.}, ``{FORGE}: Force-guided exploration for robust
  contact-rich manipulation under uncertainty,'' \emph{RAL}, vol.~10, no.~5,
  pp. 4436--4443, 2025.

\bibitem{zhang2026touchguide}
Z.~Zhang \emph{et~al.}, ``{TouchGuide}: Inference-time steering of visuomotor
  policies via touch guidance,'' \emph{arXiv preprint arXiv:2601.20239}, 2026.

\bibitem{ortho6}
Y.~Zhou \emph{et~al.}, ``On the continuity of rotation representations in
  neural networks,'' in \emph{CVPR}, 2019, pp. 5745--5753.

\bibitem{wu2023gello}
P.~Wu \emph{et~al.}, ``{GELLO}: A general, low-cost, and intuitive
  teleoperation framework for robot manipulators,'' in \emph{IROS}, 2024, pp.
  12\,156--12\,163.

\bibitem{dosovitskiy2020image}
A.~Dosovitskiy \emph{et~al.}, ``An image is worth 16x16 words: Transformers for
  image recognition at scale,'' in \emph{ICLR}, 2021.

\bibitem{radford2021clip}
A.~Radford \emph{et~al.}, ``Learning transferable visual models from natural
  language supervision,'' in \emph{ICML}, 2021, pp. 8748--8763.

\bibitem{dasari2025ingredients}
S.~Dasari \emph{et~al.}, ``The ingredients for robotic diffusion
  transformers,'' in \emph{ICRA}.\hskip 1em plus 0.5em minus 0.4em\relax IEEE,
  2025, pp. 15\,617--15\,625.

\bibitem{edm}
T.~Karras, M.~Aittala, T.~Aila, and S.~Laine, ``Elucidating the design space of
  diffusion-based generative models,'' in \emph{NeurIPS}, 2022.

\bibitem{ho2022video}
J.~Ho \emph{et~al.}, ``Video diffusion models,'' in \emph{NeurIPS}, 2022, pp.
  8633--8646.

\bibitem{shukor2025smolvla}
M.~Shukor \emph{et~al.}, ``{SmolVLA}: A vision-language-action model for
  affordable and efficient robotics,'' \emph{arXiv preprint arXiv:2506.01844},
  2025.

\bibitem{aburub2026learning}
M.~Aburub, C.~C. Beltran-Hernandez, T.~Kamijo, and M.~Hamaya, ``Learning
  diffusion policies from demonstrations for compliant contact-rich
  manipulation,'' in \emph{SII}, 2026, pp. 28--34.

\end{thebibliography}
